\PassOptionsToPackage{dvipsnames,table}{xcolor}
\documentclass{article}
\usepackage{colm2026_conference}
\pdfoutput=1
\usepackage{natbib}
\setcitestyle{authoryear,round,citesep={;},aysep={,},yysep={;}}
\let\cite\citep
\usepackage{booktabs}
\usepackage{graphicx}
\usepackage{float}
\usepackage{enumitem}
\usepackage{wrapfig}
\usepackage{needspace}
\usepackage{algorithm}
\usepackage{algpseudocode}
\usepackage{microtype}
\usepackage{amsmath}
\usepackage{amsthm}
\usepackage{colortbl}
\usepackage[utf8]{inputenc}
\usepackage{caption}
\usepackage{subcaption}
\usepackage{setspace}
\usepackage{url}
\usepackage{multirow}
\usepackage{tabularx}
\usepackage{blindtext}
\usepackage{pgfplots}
\pgfplotsset{compat=1.18}
\usepackage{tikz}
\usetikzlibrary{er,positioning,bayesnet}
\usepackage{makecell}
\usepackage{tipa}
\usepackage{siunitx}
\usepackage{nicefrac}
\usepackage{tocloft}
\usepackage{listings}
\usepackage{cleveref}
\usepackage{placeins}
\usepackage{rotating}
\usepackage{silence}
\usepackage{tablefootnote}
\usepackage{threeparttable}
\tcbuselibrary{raster}
\tcbset{
  research question/.style={
    colback=baidublue!12,
    colframe=baidured,
    boxrule=0.75pt,
    arc=1mm,
    boxsep=3pt,
    left=5pt,
    right=5pt,
    top=3pt,
    bottom=3pt,
    before skip=5pt,
    after skip=8pt
  }
}
\usepackage{xltabular}
\usepackage{adjustbox}
\usepackage{xurl}
\usepackage[normalem]{ulem}
\useunder{\uline}{\ul}{}
\usepackage{newtxtext,newtxmath}
\usepackage{CJKutf8}
\usepackage{pifont}

\definecolor{lightgray}{rgb}{0.9,0.9,0.9}
\definecolor{darkgreen}{rgb}{0.0, 0.6, 0.0}
\definecolor{pyellow}{RGB}{255,245,200}
\definecolor{dsdblue}{RGB}{230,242,255}
\makeatletter
\newcommand{\dsdrow}{\noalign{\begingroup\color{dsdblue}%
  \hrule width\linewidth height\dimexpr\ht\@arstrutbox+\dp\@arstrutbox\relax
  \kern-\dimexpr\ht\@arstrutbox+\dp\@arstrutbox\relax\endgroup}}
\makeatother

\usepackage{amsmath,amsfonts,bm}

\def\eqref#1{equation~\ref{#1}}

\def\1{\bm{1}}

\DeclareMathAlphabet{\mathsfit}{\encodingdefault}{\sfdefault}{m}{sl}
\SetMathAlphabet{\mathsfit}{bold}{\encodingdefault}{\sfdefault}{bx}{n}

\newcommand*\justify{%
  \fontdimen2\font=0.4em%
  \fontdimen3\font=0.2em%
  \fontdimen4\font=0.1em%
  \fontdimen7\font=0.1em%
  \hyphenchar\font=`\-%
}

\renewcommand{\texttt}[1]{%
  \begingroup
  \ttfamily
  \begingroup\lccode`~=`/\lowercase{\endgroup\def~}{/\discretionary{}{}{}}%
  \begingroup\lccode`~=`[\lowercase{\endgroup\def~}{[\discretionary{}{}{}}%
  \begingroup\lccode`~=`.\lowercase{\endgroup\def~}{.\discretionary{}{}{}}%
  \catcode`/=\active\catcode`[=\active\catcode`.=\active
  \justify\scantokens{#1\noexpand}%
  \endgroup
}

\title{\centering{Direction-Stratified Distillation: Directional Supervision and Gradient Concentration in On-Policy Distillation}}
\headertitle{Direction-Stratified Distillation}
\reportdate{\today}

\author{
 \centering
 \small{}
\textbf{Jian Xiong$^{1,2}$\quad Jingbo Zhou$^{2,*,\dagger}$\quad Lemao Liu$^{1}$\quad Dejing Dou$^{1,3,*}$\quad Hua Wu$^{2,*}$} \\
\vspace{1em}
 \centering
 \small{}
  $^{1}$Fudan University \quad
  $^{2}$Large Model Frontier Research Department, Baidu Inc. \quad
  $^{3}$BEDI Cloud \\
  \vspace{0.4em}
$^{*}$Corresponding authors \hspace{4mm} $^{\dagger}$Project Lead
\\
  \vspace{0.4em}
   \centering
   \small{}
  \texttt{jxiong26@m.fudan.edu.cn \quad \{zhoujingbo, wu\_hua\}@baidu.com \quad doudejing@fudan.edu.cn}
}

\reportabstract{
On-policy distillation (OPD) provides dense token-level teacher feedback on student-generated responses. Since the utility of this supervision varies across tokens, recent work has moved beyond full-token updates toward selectively supervising informative positions. However, effectively selecting these positions remains an open question. We observe that selection strategies based primarily on global ranking by absolute correction magnitude suffer from an inherent directional imbalance. Owing to the asymmetric distribution of teacher--student log-probability differences, global ranking disproportionately favors negative corrections over positive ones, thereby altering their relative contributions to the training objective. To address this, we propose Direction-Stratified Distillation (DSD), which partitions tokens by the sign of their correction signals and ranks them independently within each partition. By retaining an equal fraction of top-ranked tokens from each, DSD preserves the original proportions of positive and negative corrections while prioritizing the largest teacher--student discrepancies. Our gradient analysis further identifies 40\% retention as the ``sweet spot'' for DSD. At this retention rate, the selected tokens capture nearly all of the gradient component aligned with the full-token update, while including additional tokens yields diminishing gains in signal-to-noise ratio (SNR). Extensive experiments across mathematical reasoning and code generation demonstrate that DSD consistently outperforms full-token OPD and other competitive baselines in average benchmark performance, achieving relative gains of 1.81\% to 5.96\% over the full-token baseline. Overall, our findings establish DSD as a robust and scalable method for precise token-level supervision, highlighting the importance of jointly optimizing supervision quantity and directional composition in OPD. Code is available at \url{https://github.com/baidu-frontier-research/DSD}.
}

\begin{document}
\maketitle

\section{Introduction}
\label{sec:introduction}
On-policy distillation (OPD) trains a language model on its own responses using token-level feedback from a strong teacher~\citep{agarwal2024gkd,gu2024minillm,lu2025opd}. In contrast, supervised fine-tuning (SFT) learns from fixed off-policy demonstrations, while reinforcement learning (RL) trains on model-generated trajectories but typically relies on outcome rewards or additional reward modeling for dense process supervision~\citep{ouyang2022training,cui2025process}. By combining student-generated trajectories with dense teacher feedback, OPD mitigates the off-policy distribution mismatch of SFT without incurring the reward-modeling overhead of RL, making it increasingly effective for LLM post-training on complex tasks such as mathematical reasoning and code generation.

Despite these advantages, standard OPD updates all tokens uniformly, even though recent studies show that the utility of OPD supervision varies substantially across positions. This has motivated selective methods that supervise only a subset of informative tokens. For example, TIP selects positions based on student uncertainty and teacher--student disagreement~\citep{xu2026tiptokenimportanceonpolicy}, while TIDE identifies student-excess and student-deficit mismatches and corrects each with direction-specific guidance~\citep{yu2026mismatchmattersonpolicydistillation}. These methods primarily focus on \emph{which} tokens to supervise. However, token selection also implicitly alters both supervision quantity and the balance between positive and negative corrections (increasing versus decreasing sampled-token probabilities). To the best of our knowledge, these effects have not been systematically examined, raising two key questions: (1) How does ranking tokens by correction magnitude affect the proportions of positive and negative corrections? (2) What fraction of tokens needs to be retained to preserve an effective training signal?

\begin{figure}[t]
    \centering
    \includegraphics[width=\linewidth]{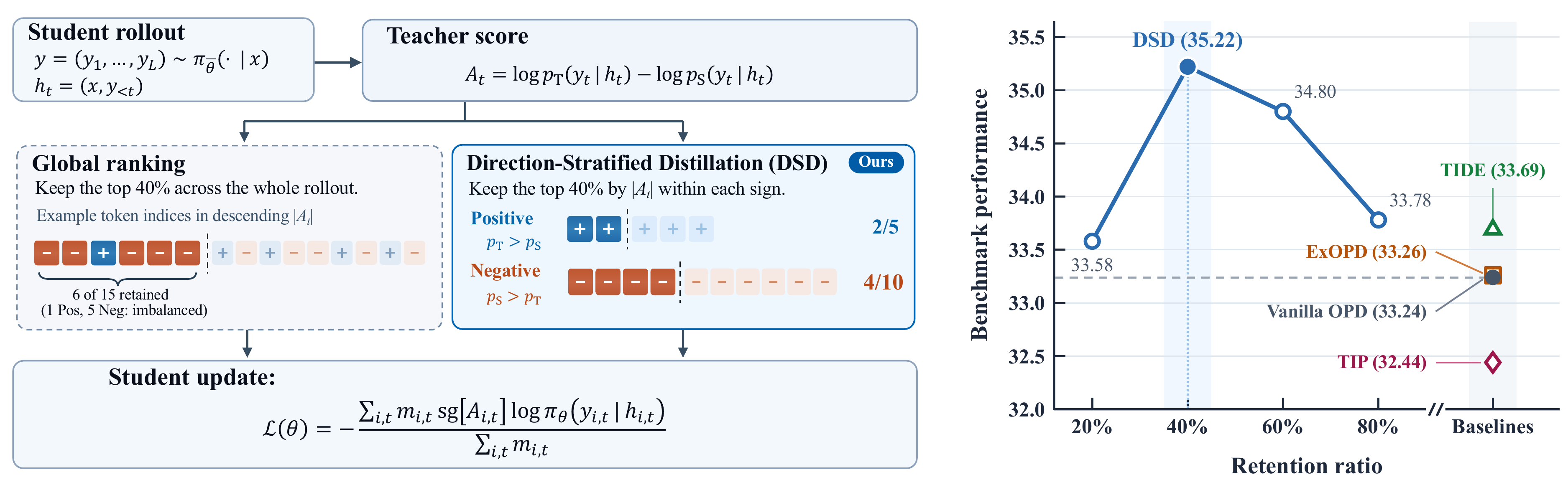}
    \caption{\textbf{DSD training workflow and retention results.} \textbf{Left:} For each student rollout, teacher and student probabilities ($p_{\mathrm{T}}$ and $p_{\mathrm{S}}$) define corrections $A_t=\log p_{\mathrm{T}}-\log p_{\mathrm{S}}$. Global ranking by $|A_t|$ selects one positive and five negative tokens in this example, implicitly reweighting supervision toward negative corrections. DSD retains 40\% within each direction (two of five positive and four of ten negative tokens), preserving their original proportions (\Cref{sec:direction-partition}). The student minimizes the OPD loss averaged over selected positions. $m_{i,t}$ is the selection mask and $\operatorname{sg}$ denotes stop-gradient. \textbf{Right:} Average evaluation scores for different retention fractions in 1.5B mathematical reasoning. Retaining 40\% performs best among the tested fractions and exceeds all compared baselines. The same selection rule improves performance with larger teachers and transfers to code generation (\Cref{sec:experiments}).}
    \label{fig:main-overview}
\end{figure}

Our key insight is that token selection in OPD is affected by an inherent asymmetry in teacher--student log-probability differences. Specifically, as shown in Figure~\ref{fig:main-overview}, consider the token-level correction $A_t = \log p_{\mathrm{T}}(y_t \mid h_t) - \log p_{\mathrm{S}}(y_t \mid h_t)$ under on-policy sampling, where each token $y_t \sim p_{\mathrm{S}}(\cdot \mid h_t)$ is drawn from the student policy and thus typically has non-negligible $p_{\mathrm{S}}(y_t \mid h_t)$. For positive corrections ($A_t > 0$), the constraint $p_{\mathrm{T}}(y_t \mid h_t) \le 1$ implies $A_t \le -\log p_{\mathrm{S}}(y_t \mid h_t)$. Because low-probability tail tokens are seldom sampled from the student policy, large positive corrections are naturally rare. In contrast, negative corrections ($A_t < 0$) have no such magnitude bound. Whenever the student generates a token that the teacher deems implausible, $p_{\mathrm{T}}(y_t \mid h_t) \to 0$ drives $\log p_{\mathrm{T}}(y_t \mid h_t) \to -\infty$, allowing $|A_t|$ to grow arbitrarily large. Consequently, global ranking by $|A_t|$ systematically favors negative corrections (\Cref{fig:main-overview}). For example, at 40\% retention, global ranking retains only 27.22\% of positive-correction tokens compared to 47.31\% of negative-correction tokens. Because the loss is averaged over the selected tokens, this imbalance implicitly reweights the two correction directions (see \Cref{sec:direction-partition} for details).

To this end, we introduce \textbf{Direction-Stratified Distillation (DSD)}, which selects strong corrections while preserving their directional composition. Within each rollout, DSD partitions tokens by the sign of $A_t$ and retains the same fraction of tokens with the largest $|A_t|$ in each partition (\Cref{fig:main-overview}). It keeps the original sampled-token OPD correction and averages the loss over selected positions. By applying equal retention rates to both signs, DSD preserves the original proportion of positive and negative tokens in the loss average, avoiding the implicit directional reweighting of global ranking.

Empirically, retaining 40\% within each direction achieves the best performance among the compared OPD methods in all four settings (Figure~\ref{fig:main-overview}, Table~\ref{tab:math-results} and Table~\ref{tab:code-results}). In mathematical reasoning, the relative gain over vanilla OPD is 5.96\% with a 1.5B teacher and student, and 1.81\% with a 14B teacher and 4B student. The same rule transfers to code generation with a 4B student under both Qwen3-14B and Qwen3-Coder-30B-A3B-Instruct teachers. Ablations in mathematics and code identify 40\% as the best retention fraction among 20\%, 40\%, 60\%, and 80\%, and favor separate ranking over global ranking at the same 40\% retention (\Cref{tab:retention-ablation,tab:code-retention-ablation}).

Gradient analysis connects this retention preference to concentrated supervision and diminishing returns (\Cref{sec:effect}). Retaining only 20\% omits an appreciable gradient component aligned with the full-token update, whereas at 40\% the omitted gradient is small in both magnitude and projection. Across batches, the gradient signal-to-noise ratio (SNR) also approaches saturation at 40\%, with little further benefit from higher retention. These complementary diagnostics indicate diminishing returns from supervision beyond 40\% retention. Our contributions are threefold:
\begin{itemize}[leftmargin=*,topsep=3pt,itemsep=2pt,parsep=0pt]
    \item \textbf{Direction-stratified distillation.} We identify how global ranking by correction magnitude can favor negative signals and implicitly reweight supervision. DSD addresses this effect by retaining the same fraction of tokens within each correction direction. It prioritizes large discrepancies while preserving the original directional proportions in the loss averaging weights and retaining the sampled-token OPD correction.
    \item \textbf{Transfer across model scales and domains.} With a fixed 40\% retention rule, DSD achieves the best performance among the compared methods across four settings, spanning 1.5B mathematical reasoning, 14B-to-4B distillation, and code generation with two teachers. Ablations in mathematics and code further show that increasing retention beyond 40\% reduces performance, while separate ranking improves over global ranking at the same fraction.
    \item \textbf{Gradient-view explanation of retention.} We examine both the net gradient omitted by selection and the consistency of retained gradients across batches. Retaining 20\% discards an appreciable component aligned with the full update, while 40\% leaves a small residual and approaches SNR saturation. These observations connect the preferred retention fraction to concentrated supervision and diminishing returns from additional tokens.
\end{itemize}

\section{Related Work}
\label{sec:related-work}

\paragraph{LLM Post-Training.} Supervised fine-tuning (SFT) learns from fixed demonstrations~\citep{ouyang2022training,chung2024scaling}, which may be teacher-generated through sequence-level distillation~\citep{kim2016sequence}. These off-policy prefixes can differ from those encountered during student generation~\citep{agarwal2024gkd}. Reinforcement learning (RL) uses model-generated trajectories and rewards from learned models or verifiers~\citep{ouyang2022training,xiong-etal-2026-aapo,zhang2026omegausebuildinggeneralpurposegui}, but outcome rewards leave individual token contributions unresolved. Process reward models~\citep{lightman2024verify} and implicit process rewards learned from outcome labels~\citep{cui2025process} provide finer feedback through additional reward modeling. Explicit process supervision can also require step-level annotations. OPD instead supplies dense teacher guidance on student-generated prefixes without a separate reward model or token-level correctness labels~\citep{lu2025opd}.

\paragraph{On-Policy Distillation.} Generalized Knowledge Distillation (GKD) combines fixed-data and student-generated trajectories with a flexible choice of divergence~\citep{agarwal2024gkd}. MiniLLM~\citep{gu2024minillm} optimizes reverse KL through policy gradients, favoring teacher modes that a smaller student can represent. ExOPD~\citep{yang2026exopd} formulates OPD as dense KL-constrained RL and increases the reward weight relative to the KL regularizer.
Several methods refine where supervision is applied. \citet{li2026rethinking} relate successful OPD to teacher--student compatibility and alignment on shared high-probability vocabulary entries. Prune-OPD~\citep{yang2026pruneopdefficientreliableonpolicy} attenuates supervision after trajectory drift using prefix compatibility, with an option to shorten generation. TIP~\citep{xu2026tiptokenimportanceonpolicy} uses student entropy and teacher--student divergence to select both uncertain positions and confident positions with large disagreement.
Other methods adapt updates to correction direction. AOPD~\citep{jia2026aopd} preserves positive reinforcement and replaces non-positive advantage updates with localized distribution matching. TIDE~\citep{yu2026mismatchmattersonpolicydistillation} selects student-excess and student-deficit positions separately, applying bounded Hellinger shaping to sampled excesses and teacher top-$K$ guidance to underrepresented alternatives. DSD retains the original sampled-token correction and selects a fixed fraction within each sign partition of a rollout.

\section{Preliminaries}
\label{sec:preliminaries}
\subsection{On-Policy Distillation}
\label{sec:opd-background}
Let $\pi_\theta$ denote a student language model with parameters $\theta$ and $\pi_{\mathrm{T}}$ a fixed teacher, defined over a shared token vocabulary $\mathcal{V}$. Given a prompt $x\sim\mathcal{D}$ from the training prompt distribution $\mathcal{D}$, OPD generates a response $y=(y_1,\ldots,y_L)$ of length $L$ from the student and evaluates teacher feedback on the resulting prefixes~\citep{lu2025opd}. At position $t$, both models condition on the same context $h_t=(x,y_{<t})$. We abbreviate their next-token probabilities as $p_t(v)=\pi_\theta(v\mid h_t)$ and $q_t(v)=\pi_{\mathrm{T}}(v\mid h_t)$ for $v\in\mathcal{V}$.

We consider OPD with the token-level reverse Kullback--Leibler (KL) objective. Let $\bar\theta$ denote the student parameters used to collect the current rollouts. The objective for an update is
\begin{equation}
    \mathcal{L}_{\mathrm{OPD}}(\theta;\bar\theta)
    =\mathbb{E}_{x\sim\mathcal{D},\,y\sim\pi_{\bar\theta}(\cdot\mid x)}
    \left[\sum_{t=1}^{L}\ell_t^{\mathrm{full}}(\theta)\right],
    \qquad
    \ell_t^{\mathrm{full}}(\theta)
    =\sum_{v\in\mathcal{V}}p_t(v)\log\frac{p_t(v)}{q_t(v)}.
    \label{eq:opd-objective}
\end{equation}
The rollout policy is refreshed from the student during training. Within each update, the sampled contexts and $\bar\theta$ are held fixed. OPD therefore optimizes the student's next-token distributions at the on-policy generated contexts.

\subsection{Top-\texorpdfstring{$k$}{k} and Sampled-Token OPD}
\label{sec:opd-variants}
\paragraph{Top-$k$ OPD.}
Top-$k$ OPD restricts the vocabulary entries compared at each position. We describe student top-$k$ selection, where $S_t=\operatorname{TopK}(p_t,k)\subseteq\mathcal{V}$ contains the $k$ tokens with the highest student probabilities~\citep{li2026rethinking}. Both models compute log-probabilities using a full-vocabulary log-softmax and gather the entries indexed by $S_t$, without renormalizing over this subset. Writing their logits as $z_t^{\mathrm{S}}$ and $z_t^{\mathrm{T}}$, the gathered values are
\begin{equation}
    \log p_t(v)=z_t^{\mathrm{S}}(v)-\log\sum_{u\in\mathcal{V}}\exp z_t^{\mathrm{S}}(u),
    \qquad
    \log q_t(v)=z_t^{\mathrm{T}}(v)-\log\sum_{u\in\mathcal{V}}\exp z_t^{\mathrm{T}}(u),
    \qquad v\in S_t.
    \label{eq:topk-distributions}
\end{equation}
The per-position loss replaces $\ell_t^{\mathrm{full}}$ in \Cref{eq:opd-objective} with the truncated reverse-KL sum
\begin{equation}
    \ell_t^{\mathrm{top}\text{-}k}(\theta)
    =\sum_{v\in S_t}p_t(v)
    \log\frac{p_t(v)}{q_t(v)}.
    \label{eq:topk-loss}
\end{equation}
The truncated sum recovers $\ell_t^{\mathrm{full}}$ when $S_t=\mathcal{V}$. Thus, $k$ controls the vocabulary support at each position, a different choice from the selection of response positions studied in \Cref{sec:dsd}.

\paragraph{Sampled-token OPD.}
Sampled-token OPD evaluates the log-probability ratio for the generated token $y_t$~\citep{lu2025opd}. At the on-policy point $\theta=\bar\theta$, we have $y_t\sim p_t(\cdot)$ conditional on $h_t$, so the estimate
\begin{equation}
    \widehat\ell_t^{\mathrm{sample}}
    =\log\frac{p_t(y_t)}{q_t(y_t)},
    \qquad
    \mathbb{E}_{y_t\sim p_t}[\widehat\ell_t^{\mathrm{sample}}\mid h_t]
    =\ell_t^{\mathrm{full}}
    \label{eq:sampled-kl}
\end{equation}
is unbiased for the full-vocabulary KL at that context. Estimating its gradient requires accounting for the dependence of the sampling distribution on the student parameters. The correction signal below provides the corresponding policy-gradient surrogate. We use sampled-token OPD throughout the rest of the paper.

\subsection{Positive and Negative Token Correction Signals}
\label{sec:token-correction}
Using full-vocabulary probabilities, define the teacher-to-student log ratio for token $v$ at context $h_t$:
\begin{equation}
    A_t(v)=\log\frac{q_t(v)}{p_t(v)},
    \qquad A_t=A_t(y_t).
    \label{eq:token-correction}
\end{equation}
Thus, the sampled KL estimate is $\widehat\ell_t^{\mathrm{sample}}=-A_t$. A generated token has a positive correction signal when $A_t>0$, meaning that the teacher assigns it higher probability than the student. It has a negative correction signal when $A_t<0$, meaning that the student assigns it higher probability than the teacher. These signs describe a local probability mismatch, but do not label a token as semantically correct or incorrect.

The correction signal also determines whether a token's direct update increases or decreases its log-probability. At a fixed context, the full-vocabulary reverse-KL gradient satisfies
\begin{equation}
    \nabla_\theta\ell_t^{\mathrm{full}}
    =-\mathbb{E}_{v\sim p_t}\left[A_t(v)\nabla_\theta\log p_t(v)\right].
    \label{eq:opd-local-gradient}
\end{equation}
Consequently, sampled-token OPD can use the surrogate loss
\begin{equation}
    \ell_t^{\mathrm{PG}}
    =-\operatorname{sg}[A_t]\log p_t(y_t),
    \qquad
    g_t=\nabla_\theta\ell_t^{\mathrm{PG}}
    =-A_t\nabla_\theta\log p_t(y_t),
    \label{eq:token-gradient}
\end{equation}
where $\operatorname{sg}$ denotes stop-gradient and the estimator is evaluated at $\theta=\bar\theta$. Under gradient descent, a positive signal contributes an update toward increasing the sampled token's log-probability, while a negative signal contributes an update toward decreasing it. The magnitude $|A_t|$ measures the log-probability mismatch, and the gradient contribution $g_t$ also depends on $\nabla_\theta\log p_t(y_t)$.

\section{Direction-Stratified Distillation}
\label{sec:dsd}
Global ranking by correction magnitude can disproportionately favor negative corrections, thereby altering the relative weights of positive and negative corrections in the distillation objective. To address this imbalance, we propose Direction-Stratified Distillation (DSD), which prioritizes large teacher--student discrepancies while preserving the original proportions of the two correction directions. Specifically, within each rollout, DSD partitions response positions according to the sign of $A_t$ and retains the same fraction of positions with the largest $|A_t|$ from each partition. The sampled-token OPD loss is then averaged over the retained positions.

\subsection{Token Partitioning by Correction Direction}
\label{sec:direction-partition}
For a response $y$ generated by $\pi_{\bar\theta}$, we evaluate the teacher and student log-probabilities on each original prefix $h_t=(x,y_{<t})$ to obtain $A_t$ from \Cref{eq:token-correction}. Partitioning and ranking use these signals at $\theta=\bar\theta$.

We partition the response positions according to their correction directions:
\begin{equation}
    \mathcal{I}^{+}(y)=\{t\in\{1,\ldots,L\}:A_t>0\},
    \qquad
    \mathcal{I}^{-}(y)=\{t\in\{1,\ldots,L\}:A_t<0\}.
    \label{eq:direction-partition}
\end{equation}
The two sets contain sampled tokens that the student underestimates and overestimates, respectively. Tokens with $A_t=0$ have no correction signal and are excluded. Ranking globally by $|A_t|$ can disproportionately retain negative corrections because the two directions have asymmetric magnitude distributions.
We first explain why global ranking can favor negative corrections and then show how unequal retention rates change the weights of the two directions.

\paragraph{Why global ranking favors negative corrections.}
Under on-policy sampling, the two correction directions have different magnitude constraints. At a fixed context $h_t$ and $\theta=\bar\theta$, a positive signal satisfies
\begin{equation}
    0<A_t=\log\frac{q_t(y_t)}{p_t(y_t)}
    \leq-\log p_t(y_t),
    \label{eq:positive-correction-bound}
\end{equation}
because $q_t(y_t)\leq1$. For the full-vocabulary softmax distributions used here, $p_t(v)>0$ for every $v\in\mathcal{V}$. Sampling $y_t\sim p_t$ therefore gives
\begin{equation}
    \mathbb{E}_{y_t\sim p_t}\left[e^{A_t}\mid h_t\right]
    =\sum_{v\in\mathcal{V}}p_t(v)\frac{q_t(v)}{p_t(v)}
    =1,
    \qquad
    \Pr_{y_t\sim p_t}(A_t\geq a\mid h_t)\leq e^{-a},
    \quad a>0,
    \label{eq:positive-correction-tail}
\end{equation}
where the tail bound follows from Markov's inequality. Thus, the probability of a large positive signal is bounded exponentially in its magnitude. By contrast, for a token with fixed nonzero student probability, a negative signal has magnitude $|A_t|=\log(p_t(y_t)/q_t(y_t))$, which can grow arbitrarily large as $q_t(y_t)\to0$ without reducing its probability of being sampled by the student. Consistent with this asymmetry, \citet{yu2026mismatchmattersonpolicydistillation} report that the 1\% of tokens with the most negative correction signals account for nearly half of the total gradient in their OPD training experiments. A preference for negative corrections under global ranking can then alter the relative weights of the two directions in the training objective.

\paragraph{How global ranking reweights correction directions.}
Let $n_\sigma$ and $k_\sigma$ denote the numbers of candidate and selected tokens, respectively, in direction $\sigma\in\{+,-\}$ across a batch of rollouts. Under the selected-token averaging used in \Cref{eq:dsd-objective}, the gradient decomposes as
\begin{equation}
    G_{\mathrm{sel}}
    =\frac{k_+}{k_++k_-}\bar G_+
    +\frac{k_-}{k_++k_-}\bar G_-,
    \label{eq:directional-reweighting}
\end{equation}
where $\bar G_+$ and $\bar G_-$ are the mean gradients of the selected positive- and negative-correction tokens, respectively, as defined in \Cref{eq:token-gradient}. The selected set is nonempty, while an empty direction contributes zero. Global ranking within each rollout can yield unequal retention rates, $k_+/n_+\neq k_-/n_-$, changing the relative coefficients of the two mean gradients. We observe this imbalance when selecting the top 40\% of tokens globally by $|A_t|$: only 27.22\% of positive tokens are retained, compared with 47.31\% of negative tokens. DSD instead retains 40\% within each correction partition, giving $k_\sigma\approx0.4n_\sigma$. The averaging weights therefore preserve the original proportions of positive and negative candidates. Ranking within each partition prioritizes the largest correction magnitudes, so the mean gradient within each direction still depends on the selected tokens.

\subsection{Token Selection by Correction Magnitude}
\label{sec:discrepancy-selection}
Within each partition, DSD ranks positions by the absolute difference between the teacher and student log-probabilities of the generated token. This score equals the magnitude of the correction signal:
\begin{equation}
    d_t=\left|\log q_t(y_t)-\log p_t(y_t)\right|
    =|A_t|
    =\begin{cases}
        A_t, & t\in\mathcal{I}^{+},\\
        -A_t, & t\in\mathcal{I}^{-}.
    \end{cases}
    \label{eq:probability-discrepancy}
\end{equation}
Ranking by $|A_t|$ places positive signals in descending order of $A_t$ and negative signals in ascending order of $A_t$. The signed signal still determines the update in \Cref{eq:token-gradient}.

Let $\rho\in(0,1]$ denote the retention fraction. We use $\rho=0.4$ in the main experiments and vary only $\rho$ in the retention-fraction ablation. Define $\operatorname{TopFrac}_{\rho}(\mathcal{I};d)$ to return the indices of the largest $\rho$ fraction of scores $d_t$ among $t\in\mathcal{I}$, and to return the empty set when $\mathcal{I}$ is empty. The retained positions and mask are
\begin{equation}
    \mathcal{K}^{\sigma}(y)
    =\operatorname{TopFrac}_{\rho}(\mathcal{I}^{\sigma}(y);d),
    \quad \sigma\in\{+,-\},
    \quad
    m_t(y)=\mathbf{1}\left[t\in\mathcal{K}^{+}(y)\cup\mathcal{K}^{-}(y)\right].
    \label{eq:dsd-mask}
\end{equation}
Selection is performed independently for each rollout, retaining a fraction $\rho$ of its nonzero $A_t$ tokens.

The mask selects response positions, whereas $S_t$ in \Cref{eq:topk-loss} selects vocabulary entries at a given position. All generated tokens remain in the prefixes used to score later positions, including those with $m_t=0$, which contribute no direct distillation loss. The selection mask is recomputed for each rollout based on the current correction signals, allowing the retained positions to vary as the student evolves, even with a fixed $\rho$. The retention fraction $\rho$ determines the proportion of response positions that contribute directly to the distillation loss, while the student generates and the teacher scores the entire response.

Using the sampled-token OPD surrogate in \Cref{eq:token-gradient}, the masked loss at position $t$ is
\begin{equation}
    \ell_t^{\mathrm{DSD}}(\theta;\bar\theta)
    =m_t(y)\,\ell_t^{\mathrm{PG}}(\theta)
    =-m_t(y)\operatorname{sg}[A_t]\log p_t(y_t).
    \label{eq:dsd-token-loss}
\end{equation}
For a batch of $N$ rollouts, $\mathcal{B}=\{(x^{(i)},y^{(i)})\}_{i=1}^{N}$, let $\mathcal{K}_{\mathcal{B}}=\{(i,t):m_t(y^{(i)})=1\}$ collect all retained positions. The training objective is the uniform expectation over this selected set:
\begin{equation}
    \mathcal{L}_{\mathrm{DSD}}(\theta;\bar\theta,\mathcal{B})
    =\mathbb{E}_{(i,t)\sim\operatorname{Unif}(\mathcal{K}_{\mathcal{B}})}
    \left[\ell_{i,t}^{\mathrm{PG}}(\theta)\right].
    \label{eq:dsd-objective}
\end{equation}

\section{Experiments}
\label{sec:experiments}
We evaluate whether DSD consistently improves upon full-token OPD and other competitive distillation baselines across model scales and task domains. To assess the generalizability of the proposed selection strategy, we adopt a fixed retention fraction of $\rho=0.4$ across four teacher--student settings spanning mathematical reasoning and code generation. We further investigate the individual effects of the retention fraction and ranking strategy through controlled ablation studies.

\subsection{Experimental Setup}
\label{sec:experimental-setup}
\paragraph{Training data and models.}
For mathematical reasoning, we train on DAPO-Math-17K~\citep{yu2025dapo} using two teacher--student pairs. We distill JustRL-DeepSeek-1.5B~\citep{he2025justrl} into DeepSeek-R1-Distill-Qwen-1.5B~\citep{deepseek2025distillqwen} and Qwen3-14B into Qwen3-4B-Base~\citep{yang2025qwen3technicalreport}. For code generation, we train on the code subset of Eurus-2-RL-Data~\citep{cui2025process}. Both code generation settings distill Qwen3-14B or Qwen3-Coder-30B-A3B-Instruct into Qwen3-4B-Base.

\paragraph{Baselines.}
We compare DSD with vanilla OPD~\citep{lu2025opd}, ExOPD~\citep{yang2026exopd}, TIDE~\citep{yu2026mismatchmattersonpolicydistillation}, and TIP~\citep{xu2026tiptokenimportanceonpolicy}. All methods use on-policy rollouts generated by the student. DSD uses the same per-token loss as vanilla OPD and averages it over the selected positions (\Cref{eq:dsd-objective}). We set $\rho=0.4$ in all main comparisons.

\paragraph{Training and evaluation hyperparameters.}
We train the student for one epoch using AdamW with a learning rate of $10^{-6}$ and a batch size of 64. Student rollouts are generated at a temperature of 1.0 with a maximum response length of 8,192 tokens. The teacher temperature is also set to 1.0. We use vLLM~\citep{kwon2023efficient} as the inference engine during training. For evaluation, we also use vLLM, with a generation temperature of 0.7 and maximum generation lengths of 16,384 tokens for mathematical reasoning and 4,096 tokens for code generation.

\paragraph{Validation and metrics.}
We use AIME24 (avg@8)~\citep{aime24} for validation in mathematical reasoning training and MBPP (avg@4)~\citep{austin2021program} for validation in code generation training. Validation scores appear alongside the evaluation scores. To compute avg@$n$, we first average the scores of $n$ sampled responses to each problem and then average across problems. The Avg. column reports the mean across evaluation benchmarks, excluding the validation score.

\subsection{Mathematical Reasoning}
\label{sec:math-experiments}
\begin{table}[!htb]
    \centering
    \small
    \setlength{\tabcolsep}{3pt}
    \renewcommand{\arraystretch}{1.15}
    \caption{Mathematical reasoning scores. AIME24 is the validation benchmark. Avg. is the mean over AIME25, AIME26, HMMT25 (Feb), Minerva, and OlympiadBench. DSD retains 40\% of tokens within each correction partition. \textbf{Bold} denotes the best score among the distillation methods.}
    \label{tab:math-results}
    \begin{tabular*}{\linewidth}{@{\extracolsep{\fill}}lccccccc@{}}
        \toprule
        & Validation & \multicolumn{5}{c}{Evaluation} & \\
        \cmidrule(lr){2-2}\cmidrule(lr){3-7}
         & \makecell{AIME24\\avg@8} & \makecell{AIME25\\avg@8}
        & \makecell{AIME26\\avg@8} & \makecell{HMMT25 (Feb)\\avg@8}
        & \makecell{Minerva\\avg@4} & \makecell{OlympiadBench\\avg@4} & Avg. \\
        \midrule
        \multicolumn{8}{l}{\textbf{(Teacher, Student): (JustRL-DeepSeek-1.5B, DeepSeek-R1-Distill-Qwen-1.5B)}} \\
        Student & 25.83 & 25.00 & 20.00 & 12.50 & 29.41 & 43.58 & 26.10 \\
        Teacher & 50.00 & 35.00 & 33.75 & 17.08 & 32.54 & 53.67 & 34.41 \\
        \midrule
        Vanilla OPD & 44.58 & 32.92 & 30.00 & 17.08 & 33.55 & 52.67 & 33.24 \\
        ExOPD & 46.25 & 32.50 & 30.42 & 19.17 & 33.09 & 51.11 & 33.26 \\
        TIDE & 45.42 & 32.92 & 28.75 & 20.42 & \textbf{33.64} & \textbf{52.71} & 33.69 \\
        TIP & \textbf{47.92} & 31.67 & 28.33 & 17.50 & 32.90 & 51.78 & 32.44 \\
        \dsdrow
        DSD & 47.50 & \textbf{35.42} & \textbf{34.17} & \textbf{22.50} & 32.90 & 51.11 & \textbf{35.22} \\
        \midrule
        \multicolumn{8}{l}{\textbf{(Teacher, Student): (Qwen3-14B, Qwen3-4B-Base)}} \\
        Student & 8.33 & 4.58 & 4.58 & 2.08 & 9.28 & 22.77 & 8.66 \\
        Teacher & 27.50 & 27.08 & 21.25 & 10.42 & 33.73 & 53.19 & 29.13 \\
        \midrule
        Vanilla OPD & 19.17 & \textbf{19.17} & 11.25 & 4.58 & \textbf{32.08} & 43.21 & 22.06 \\
        ExOPD & \textbf{20.42} & 16.67 & 12.50 & 4.17 & 30.06 & 42.77 & 21.23 \\
        TIDE & 19.17 & 16.67 & \textbf{13.75} & 5.00 & 28.86 & 41.43 & 21.14 \\
        TIP & 20.00 & 16.67 & 13.33 & 5.42 & 30.70 & 43.25 & 21.87 \\
        \dsdrow
        DSD & 20.00 & 17.08 & 12.92 & \textbf{7.92} & 30.24 & \textbf{44.14} & \textbf{22.46} \\
        \bottomrule
    \end{tabular*}
\end{table}
\FloatBarrier

We take AIME24~\citep{aime24} as the validation set during training, and evaluate mathematical reasoning on AIME25~\citep{aime25}, AIME26~\citep{aime26}, and HMMT25 (Feb)~\citep{hmmt2025archive} using avg@8, and on Minerva~\citep{lewkowycz2022minerva} and OlympiadBench~\citep{he2024olympiadbench} using avg@4.

\paragraph{Selective supervision improves OPD at 1.5B.}
Using the selected 40\% of tokens, DSD reaches an average score of 35.22, exceeding vanilla OPD by 5.96\% and TIDE, the strongest competing baseline, by 4.54\%. It also surpasses the teacher average of 34.41. The gains over vanilla OPD are concentrated on AIME25, AIME26, and HMMT25 (Feb), with relative improvements of 7.59\%, 13.90\%, and 31.73\%, respectively.

\paragraph{The advantage extends to a larger model pair.}
With Qwen3-14B as teacher and Qwen3-4B-Base as student, DSD achieves the best performance among the distillation methods, with an average score of 22.46, compared with 22.06 for vanilla OPD, a relative improvement of 1.81\%. The largest gain occurs on HMMT25 (Feb), where the score rises from 4.58 to 7.92 (72.93\% relative). On OlympiadBench, the score increases from 43.21 to 44.14 (2.15\% relative). Together, the two settings demonstrate improvements in both equal-size distillation and transfer from a larger teacher to a smaller student.

\subsection{Code Generation}
\label{sec:code-experiments}
We evaluate transfer to code generation with both teachers on HumanEval+ and MBPP+ from EvalPlus~\citep{liu2023evalplus} and LiveCodeBench (LCB) v6~\citep{jain2024livecodebench}, and use avg@4 as the evaluation metric. \Cref{tab:code-results} also reports MBPP validation scores. MBPP+ uses the same problems as MBPP with more extensive tests.

\begin{table}[!htbp]
    \centering
    \small
    \setlength{\tabcolsep}{5pt}
    \renewcommand{\arraystretch}{1.15}
    \caption{Code generation scores with Qwen3-14B or Qwen3-Coder-30B-A3B-Instruct as teacher and Qwen3-4B-Base as student. Avg. is the mean over HumanEval+, MBPP+, and LCB v6. \textbf{Bold} denotes the best score among the distillation methods within each teacher setting.}
    \label{tab:code-results}
    \begin{tabular*}{\linewidth}{@{\extracolsep{\fill}}lccccc@{}}
        \toprule
        & Validation & \multicolumn{3}{c}{Evaluation} & \\
        \cmidrule(lr){2-2}\cmidrule(lr){3-5}
         & \makecell{MBPP\\avg@4} & \makecell{HumanEval+\\avg@4}
        & \makecell{MBPP+\\avg@4} & \makecell{LCB v6\\avg@4} & Avg. \\
        \midrule
        \multicolumn{6}{l}{\textbf{(Teacher, Student): (Qwen3-14B, Qwen3-4B-Base)}} \\
        Student & 17.53 & 20.58 & 14.35 & 5.86 & 13.60 \\
        Teacher & 86.18 & 83.38 & 74.01 & 28.29 & 61.89 \\
        \midrule
        Vanilla OPD & 80.29 & 72.56 & 68.25 & 20.86 & 53.89 \\
        ExOPD & 80.16 & 69.82 & 68.39 & 19.14 & 52.45 \\
        TIDE & 80.56 & 71.19 & 68.45 & \textbf{22.71} & 54.12 \\
        TIP & 80.75 & 72.87 & \textbf{69.64} & 21.57 & 54.69 \\
        \dsdrow
        DSD & \textbf{80.95} & \textbf{75.30} & 69.25 & 21.86 & \textbf{55.47} \\
        \midrule
        \multicolumn{6}{l}{\textbf{(Teacher, Student): (Qwen3-Coder-30B-A3B-Instruct, Qwen3-4B-Base)}} \\
        Student & 17.53 & 20.58 & 14.35 & 5.86 & 13.60 \\
        Teacher & 91.07 & 87.04 & 77.18 & 38.86 & 67.69 \\
        \midrule
        Vanilla OPD & 82.74 & 70.43 & 70.63 & 23.14 & 54.73 \\
        ExOPD & 83.13 & 67.84 & 70.90 & 21.57 & 53.44 \\
        TIDE & \textbf{83.33} & 70.27 & 70.70 & 23.86 & 54.94 \\
        TIP & 83.20 & 71.95 & \textbf{71.36} & 22.86 & 55.39 \\
        \dsdrow
        DSD & 83.00 & \textbf{72.10} & 69.97 & \textbf{25.29} & \textbf{55.79} \\
        \bottomrule
    \end{tabular*}
\end{table}
\FloatBarrier

\paragraph{Performance across domains.}
Using the same Qwen3-14B teacher and Qwen3-4B-Base student as in mathematical reasoning, DSD achieves the highest average score on code generation (55.47). This corresponds to relative gains of 2.93\% over vanilla OPD (53.89) and 1.43\% over TIP (54.69). DSD outperforms vanilla OPD on all three evaluation benchmarks, with the largest absolute gain on HumanEval+ (72.56 to 75.30).

\paragraph{The advantage persists with a different teacher.}
With Qwen3-Coder-30B-A3B-Instruct as teacher and the same Qwen3-4B-Base student, DSD again achieves the best performance among the distillation methods, with an average score of 55.79, compared with 54.73 for vanilla OPD and 55.39 for TIP, corresponding to relative gains of 1.94\% and 0.72\%. DSD leads on HumanEval+ and LCB v6, with the latter improving from 23.14 under vanilla OPD to 25.29, a relative gain of 9.29\%. The improvement with both teachers supports the transferability of the fixed 40\% selection rule across teacher choices.

\subsection{Retention Fraction and Ranking Strategy}
\label{sec:retention-ablation}
We vary $\rho\in\{0.2,0.4,0.6,0.8\}$ in 1.5B mathematical reasoning and 14B-to-4B code generation, keeping the partitioning and ranking rule in \Cref{sec:dsd} fixed. \Cref{tab:retention-ablation,tab:code-retention-ablation} compare these fractions with vanilla OPD using the corresponding main evaluation benchmarks. Both settings also test global ranking at $\rho=0.4$, selecting the largest $|A_t|$ values across both directions within each rollout to isolate the ranking choice motivated in \Cref{sec:direction-partition}.
\begin{table}[!htbp]
    \centering
    \small
    \setlength{\tabcolsep}{3pt}
    \renewcommand{\arraystretch}{1.15}
    \caption{Ablations of retention fraction and ranking strategy in the 1.5B mathematical reasoning setting. Rows labeled $\rho$ rank tokens separately within each correction partition. Global rank selects 40\% of tokens by $|A_t|$ across all tokens. AIME24 is used for validation and excluded from Avg. \textbf{Bold} denotes the best score.}
    \label{tab:retention-ablation}
    \begin{tabular*}{\linewidth}{@{\extracolsep{\fill}}lccccccc@{}}
        \toprule
        & Validation & \multicolumn{5}{c}{Evaluation} & \\
        \cmidrule(lr){2-2}\cmidrule(lr){3-7}
         & \makecell{AIME24\\avg@8} & \makecell{AIME25\\avg@8}
        & \makecell{AIME26\\avg@8} & \makecell{HMMT25 (Feb)\\avg@8}
        & \makecell{Minerva\\avg@4} & \makecell{OlympiadBench\\avg@4} & Avg. \\
        \midrule
        \addlinespace[2pt]
        Student & 25.83 & 25.00 & 20.00 & 12.50 & 29.41 & 43.58 & 26.10 \\
        Teacher & 50.00 & 35.00 & 33.75 & 17.08 & 32.54 & 53.67 & 34.41 \\
        \midrule
        Vanilla OPD & 44.58 & 32.92 & 30.00 & 17.08 & 33.55 & \textbf{52.67} & 33.24 \\
        $\rho=0.2$ & 47.08 & 32.08 & 30.42 & 21.25 & 32.35 & 51.78 & 33.58 \\
        $\rho=0.4$ & 47.50 & \textbf{35.42} & \textbf{34.17} & \textbf{22.50} & 32.90 & 51.11 & \textbf{35.22} \\
        $\rho=0.6$ & \textbf{47.92} & 34.58 & 30.83 & \textbf{22.50} & \textbf{34.74} & 51.34 & 34.80 \\
        $\rho=0.8$ & 46.25 & 33.75 & 29.58 & 20.42 & 33.36 & 51.78 & 33.78 \\
        \midrule
        Global rank ($\rho=0.4$) & 46.25 & 35.00 & 32.92 & 19.58 & 33.09 & 51.82 & 34.48 \\
        \bottomrule
    \end{tabular*}
\end{table}

\begin{table}[!htbp]
    \centering
    \small
    \setlength{\tabcolsep}{5pt}
    \renewcommand{\arraystretch}{1.15}
    \caption{Ablations of retention fraction and ranking strategy for code generation with Qwen3-14B as teacher and Qwen3-4B-Base as student. Rows labeled $\rho$ use separate ranking within each correction partition. MBPP is used for validation and excluded from Avg., which averages HumanEval+, MBPP+, and LCB v6. \textbf{Bold} denotes the best score.}
    \label{tab:code-retention-ablation}
    \begin{tabular*}{\linewidth}{@{\extracolsep{\fill}}lccccc@{}}
        \toprule
        & Validation & \multicolumn{3}{c}{Evaluation} & \\
        \cmidrule(lr){2-2}\cmidrule(lr){3-5}
         & \makecell{MBPP\\avg@4} & \makecell{HumanEval+\\avg@4}
        & \makecell{MBPP+\\avg@4} & \makecell{LCB v6\\avg@4} & Avg. \\
        \midrule
        \addlinespace[2pt]
        Student & 17.53 & 20.58 & 14.35 & 5.86 & 13.60 \\
        Teacher & 86.18 & 83.38 & 74.01 & 28.29 & 61.89 \\
        \midrule
        Vanilla OPD & 80.29 & 72.56 & 68.25 & 20.86 & 53.89 \\
        $\rho=0.2$ & 80.69 & 73.17 & 68.98 & 21.71 & 54.62 \\
        $\rho=0.4$ & 80.95 & 75.30 & \textbf{69.25} & \textbf{21.86} & \textbf{55.47} \\
        $\rho=0.6$ & 80.03 & 73.48 & 68.25 & 21.29 & 54.34 \\
        $\rho=0.8$ & \textbf{81.81} & 73.02 & 69.05 & 21.29 & 54.45 \\
        \midrule
        Global rank ($\rho=0.4$) & 80.56 & \textbf{75.76} & 68.72 & 21.14 & 55.21 \\
        \bottomrule
    \end{tabular*}
\end{table}

\paragraph{Performance peaks at 40\% retention.}
In mathematical reasoning, the average evaluation score increases from 33.58 at $\rho=0.2$ to 35.22 at $\rho=0.4$, then decreases to 34.80 at $\rho=0.6$ and 33.78 at $\rho=0.8$. The 40\% setting exceeds the next-best fraction, 60\%, by 1.21\%. All four fractions outperform vanilla OPD, whose average is 33.24. More supervision therefore does not monotonically improve average performance.
On individual mathematical benchmarks, 40\% retention leads on AIME25 and AIME26 and ties with 60\% on HMMT25 (Feb), whereas 60\% leads on Minerva and the AIME24 validation set. Vanilla OPD achieves the highest OlympiadBench score among the training settings. The highest evaluation average is achieved at 40\% retention, while AIME24 validation favors 60\%.
The same retention preference holds for 14B-to-4B code generation (\Cref{tab:code-retention-ablation}). The average score is 55.47 at 40\%, compared with 54.62, 54.34, and 54.45 at 20\%, 60\%, and 80\%, respectively. This is a relative gain of 1.56\% over the next-best fraction, 20\%. Among these fractions, 40\% leads on all three evaluation benchmarks.

\paragraph{Separate ranking improves over global selection.}
In mathematical reasoning, at the same retention fraction of $\rho=0.4$, ranking separately within the two correction directions achieves an average score of 35.22, compared with 34.48 for global ranking, a relative improvement of 2.15\%. Separate ranking scores higher on AIME25, AIME26, and HMMT25 (Feb). The largest gain is on HMMT25 (Feb), where the score rises from 19.58 to 22.50, a relative improvement of 14.91\%. 
In code generation with Qwen3-14B as teacher, separate ranking also improves the average score, from 55.21 to 55.47, a relative gain of 0.47\%. It improves MBPP+ from 68.72 to 69.25 and LCB v6 from 21.14 to 21.86, while global ranking scores higher on HumanEval+ (75.76 versus 75.30). These results extend the benefit of separate ranking to the larger model pair in code generation. Global ranking at 40\% retention also exceeds vanilla OPD, ExOPD, TIDE, and TIP in average score in the two ablation settings (\Cref{tab:math-results,tab:code-results}), further supporting the effectiveness of supervising a selected 40\% of tokens.

\section{Understanding the Effect of Token Retention}
\label{sec:effect}
The ablation results in \Cref{sec:retention-ablation} show that retaining 40\% of tokens yields the highest average performance among the evaluated retention fractions in both domains. To understand why further increasing the retention fraction provides limited benefits, we investigate how token retention affects the gradient signal in on-policy distillation. Specifically, we quantify the magnitude and directional contribution of the gradients from omitted tokens relative to the full-token gradient (\Cref{sec:gradient-contributions}) and examine how the gradient signal-to-noise ratio (SNR) varies with the retention fraction (\Cref{sec:gradient-snr}).

\subsection{Gradient Contributions of Omitted Tokens}
\label{sec:gradient-contributions}
Gradient-matching methods assess the representativeness of a data subset by measuring how closely its weighted gradient approximates a reference gradient~\citep{killamsetty2021gradmatch}. Motivated by this principle, we investigate how much of the full-token gradient is attributable to the tokens excluded by DSD. Specifically, we characterize their aggregate gradient in terms of its relative magnitude and projection onto the full-token gradient.

\begin{figure}[!htbp]
    \centering
    \includegraphics[width=\linewidth]{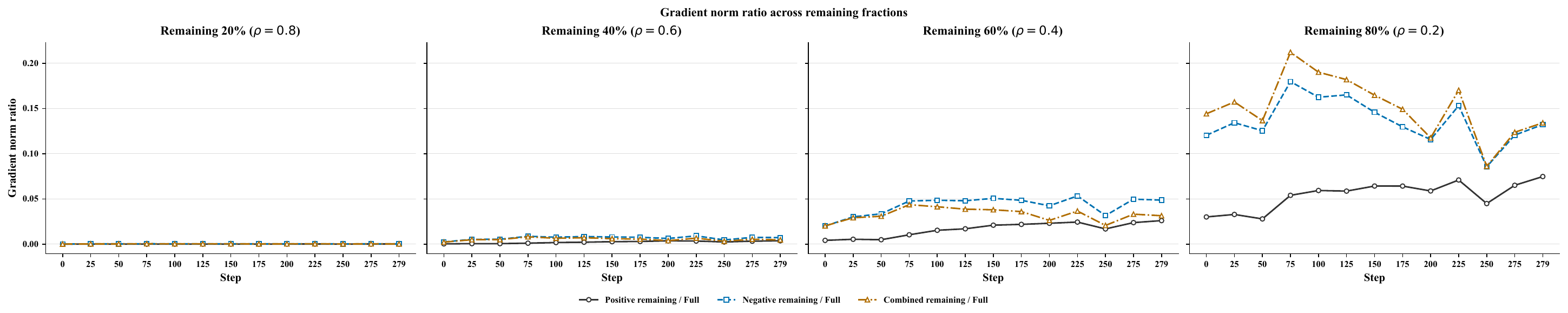}
    \caption{Gradient norm ratios for omitted tokens across retention fractions. The panels show $\rho=0.8,0.6,0.4,0.2$ from left to right, corresponding to remaining fractions of 20\%, 40\%, 60\%, and 80\%. All curves use the full gradient norm as the denominator. At $\rho=0.4$, the combined ratio stays below 0.05. At $\rho=0.2$, it peaks near 0.21.}
    \label{fig:gradient-norm-ratio}
\end{figure}

\begin{figure}[!htbp]
    \centering
    \includegraphics[width=\linewidth]{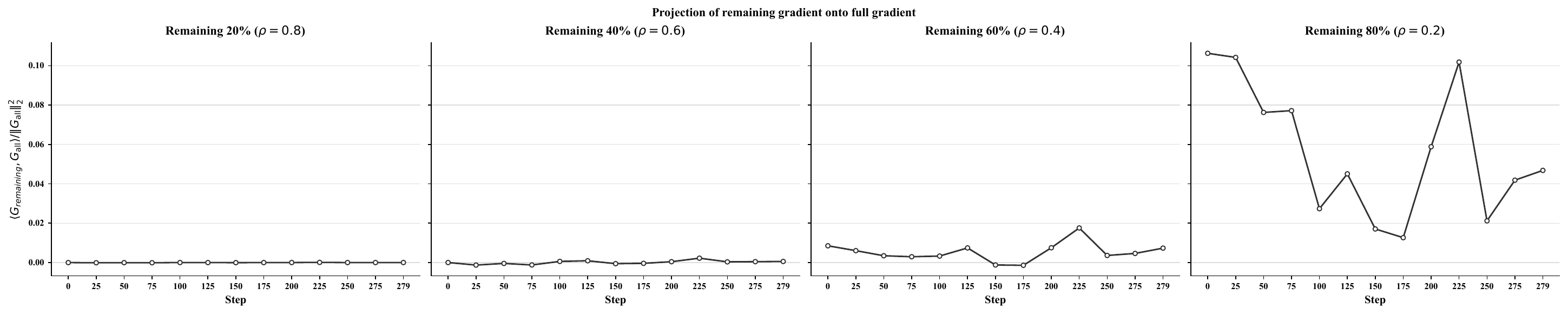}
    \caption{Projection of the combined remaining gradient onto the full gradient, normalized by the squared full gradient norm as in \Cref{eq:remaining-gradient-diagnostics}. The panel order matches \Cref{fig:gradient-norm-ratio}. At $\rho=0.2$, the coefficient remains positive and can exceed 0.10, showing that the omitted tokens carry an appreciable component along the full update direction. At $\rho\geq0.4$, this component is much smaller.}
    \label{fig:gradient-projection}
\end{figure}

\paragraph{Magnitude and directional contribution.}
For retention fraction $\rho$, let $G_{\mathrm{all}}$ and $G_{\mathrm{rem}}^{(\rho)}$ denote gradients from all and omitted response positions, respectively. The omitted gradient's relative magnitude and projection are
\begin{equation}
    R_{\mathrm{rem}}(\rho)
    =\frac{\|G_{\mathrm{rem}}^{(\rho)}\|_2}{\|G_{\mathrm{all}}\|_2},
    \qquad
    P_{\mathrm{rem}}(\rho)
    =\frac{\langle G_{\mathrm{rem}}^{(\rho)},G_{\mathrm{all}}\rangle}
    {\|G_{\mathrm{all}}\|_2^2}.
    \label{eq:remaining-gradient-diagnostics}
\end{equation}
The norm ratio $R_{\mathrm{rem}}$ measures relative magnitude. For nonzero gradients, $P_{\mathrm{rem}}=R_{\mathrm{rem}}\,\cos(G_{\mathrm{rem}}^{(\rho)},G_{\mathrm{all}})$, where $\cos(\cdot,\cdot)$ denotes cosine similarity. The projection coefficient thus captures both magnitude and alignment: positive values indicate an aligned component and negative values an opposing one. TIP similarly relates token utility to gradient alignment and second moments under smoothness and a token-separable approximation~\citep{xu2026tiptokenimportanceonpolicy}. \Cref{fig:gradient-norm-ratio} reports the gradient norm ratios for omitted tokens with positive and negative corrections, both separately and jointly, while \Cref{fig:gradient-projection} presents the normalized projection of their aggregate gradient onto the full-token gradient.

\paragraph{Gradient contributions at 40\% retention.}
At $\rho=0.4$, the remaining 60\% of tokens have a combined norm ratio below approximately 0.05 throughout the plotted steps. The projection magnitude stays below approximately 0.02 and is usually much closer to zero. At $\rho=0.6$, the norm ratio remains below approximately 0.01 with near-zero projection, and both quantities are nearly zero at $\rho=0.8$. These observations indicate that the omitted tokens collectively contribute little to the full-token gradient, although individual token gradients may still be substantial due to cancellation within the omitted set.

\paragraph{Selecting 20\% omits a substantial aligned component.}
At $\rho=0.2$, the combined remaining gradient norm is approximately 0.09 to 0.21 times the full gradient norm. Its projection coefficient is positive at every plotted step and reaches approximately 0.11. These results suggest that retaining only 20\% of tokens excludes an appreciable gradient component aligned with the full-token update, consistent with the lower average performance observed in \Cref{tab:retention-ablation}.
\FloatBarrier

\subsection{Gradient Signal-to-Noise Ratio}
\label{sec:gradient-snr}
While the preceding analysis characterizes the gradient contributions of omitted tokens, it remains unclear how token retention affects the consistency of gradient estimates across training batches. Prior work has studied the relationship between gradient variability and optimization through adaptive batching, adaptive update scaling, and gradient noise analysis~\citep{de2017automated,balles2018dissecting,mccandlish2018empirical}. Motivated by these studies, we examine the gradient signal-to-noise ratio (SNR) to quantify the strength of the mean gradient relative to its variability across batches.

\paragraph{Gradient signal and noise.}
Let $\delta_b^{(\rho)}$ denote the complete parameter gradient on batch $b$ for sampled-token OPD with retention fraction $\rho$ (\Cref{sec:discrepancy-selection}). We estimate both the gradient signal and noise using $B=8$ batches.

Signal is the norm of the mean gradient, and noise is the root mean squared deviation from that mean:
\begin{equation}
    \bar\delta^{(\rho)}=\frac{1}{B}\sum_{b=1}^{B}\delta_b^{(\rho)},
    \qquad
    \operatorname{Signal}(\rho)=\|\bar\delta^{(\rho)}\|_2,
    \qquad
    \operatorname{Noise}(\rho)
    =\sqrt{\frac{1}{B}\sum_{b=1}^{B}
    \|\delta_b^{(\rho)}-\bar\delta^{(\rho)}\|_2^2}.
    \label{eq:gradient-signal-noise}
\end{equation}
The gradient SNR is then
\begin{equation}
    \operatorname{SNR}(\rho)
    =\frac{\operatorname{Signal}(\rho)}{\operatorname{Noise}(\rho)}.
    \label{eq:gradient-snr}
\end{equation}
The inverse squared SNR is the empirical gradient variance divided by the squared mean-gradient norm, matching the form of the simple gradient noise scale~\citep{mccandlish2018empirical}. Here, batch gradients are the sampling unit. Multiplying every batch gradient by the same positive constant scales signal and noise equally, leaving SNR unchanged. SNR thus compares mean gradient strength with batch variability.

\begin{figure}[H]
    \centering
    \includegraphics[width=\linewidth]{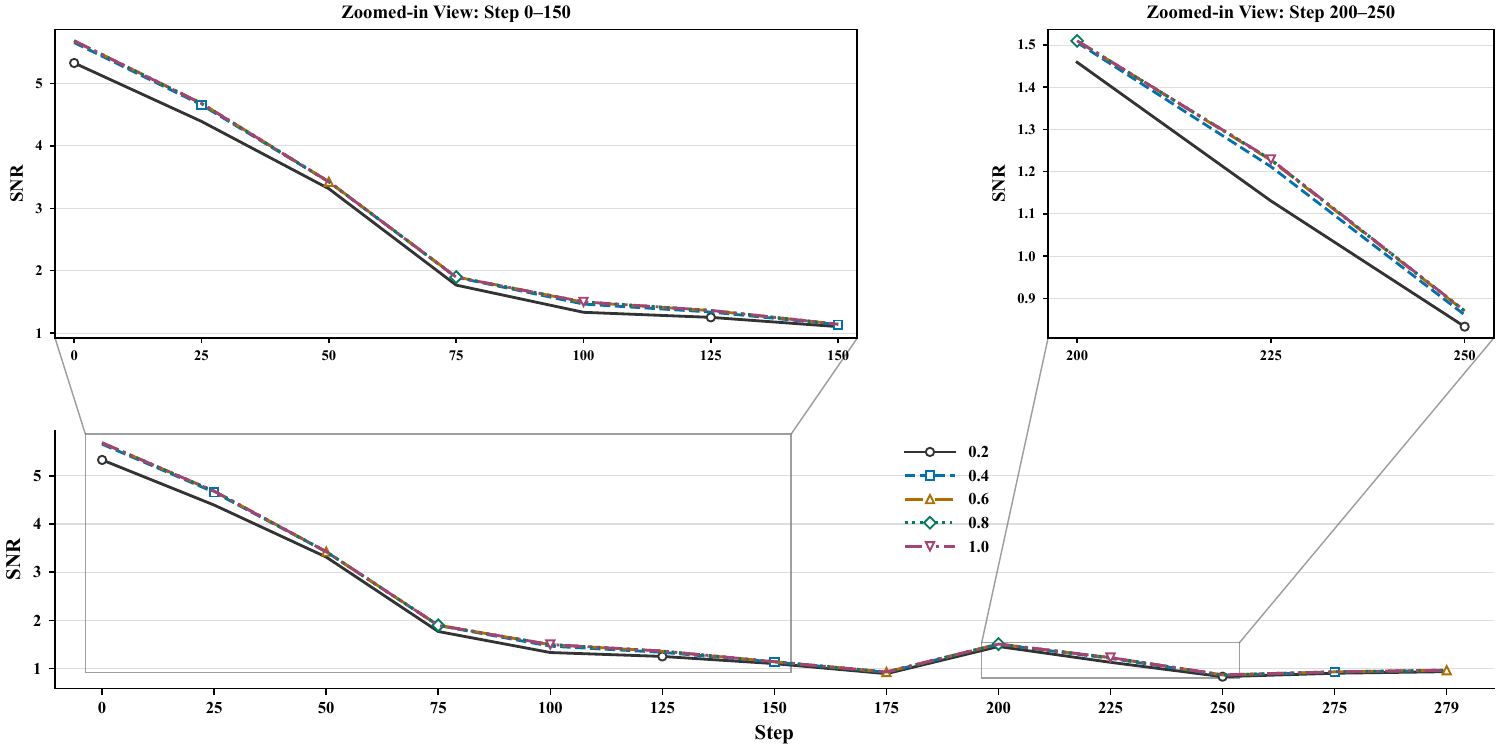}
    \caption{Gradient SNR in the 1.5B mathematical reasoning setting, defined in \Cref{eq:gradient-snr}. The SNR at 20\% retention is lower during training, while the curves for 40\%, 60\%, 80\%, and full-token supervision largely overlap.}
    \label{fig:gradient-snr}
\end{figure}

\paragraph{SNR approaches saturation at 40\% retention.}
As shown in \Cref{fig:gradient-snr}, retaining 20\% of tokens yields a modestly lower gradient SNR during parts of training. In contrast, the SNR curves for retention fractions of 40\%, 60\%, 80\%, and 100\% largely overlap throughout training. This observation suggests that increasing the retention fraction beyond 40\% provides limited additional benefits in terms of gradient consistency. Together with the gradient analysis in \Cref{sec:gradient-contributions}, these results suggest that retaining 40\% of tokens preserves much of the gradient signal while achieving an SNR comparable to that of full-token supervision.

\paragraph{Relationship between gradient SNR and downstream performance.}
Although 40\% retention and full-token supervision exhibit comparable gradient SNRs, they yield different downstream performance. This distinction arises because SNR characterizes the magnitude of the mean gradient relative to its variability, while the optimization trajectory also depends on the gradient direction. Consequently, similar SNR values can correspond to different parameter updates. The retention ablation in \Cref{sec:retention-ablation} further shows that increasing the retention fraction beyond 40\% yields lower average evaluation scores at the tested fractions, despite comparable gradient SNRs.

Taken together, our analyses suggest that retaining 40\% of tokens preserves most of the gradient component aligned with the full-token update while achieving a gradient SNR comparable to that of full-token supervision. These observations provide a gradient-based explanation for the effectiveness of 40\% retention observed in \Cref{sec:retention-ablation}.
\section{Conclusion}
\label{sec:conclusion}
We show that ranking tokens globally by correction magnitude can give negative corrections disproportionate weight in the on-policy distillation (OPD) loss. To preserve the original proportions of positive and negative corrections, we introduce Direction-Stratified Distillation (DSD). Within each rollout, DSD ranks positive and negative corrections separately by magnitude and retains the same fraction from each group. Across all four settings in mathematical reasoning and code generation, DSD with 40\% retention achieves the highest average benchmark scores among the methods compared, with relative gains of 1.81\% to 5.96\% over full-token OPD. In both ablation settings, 40\% retention yields the highest average score. At this retention rate, the omitted tokens contribute little to the full-token gradient, and the gradient SNR is comparable to that of full-token OPD. With retention fixed at 40\%, DSD also outperforms global ranking on average in both domains. These findings suggest that effective token selection depends both on how many tokens are retained and on the balance of positive and negative corrections among them.
\bibliography{main}

@misc{yang2025qwen3technicalreport,
 title = {{Qwen3} Technical Report},
 author = {An Yang and Anfeng Li and Baosong Yang and Beichen Zhang and Binyuan Hui and Bo Zheng and Bowen Yu and Chang Gao and Chengen Huang and Chenxu Lv and Chujie Zheng and Dayiheng Liu and Fan Zhou and Fei Huang and Feng Hu and Hao Ge and Haoran Wei and Huan Lin and Jialong Tang and Jian Yang and Jianhong Tu and Jianwei Zhang and Jianxin Yang and Jiaxi Yang and Jing Zhou and Jingren Zhou and Junyang Lin and Kai Dang and Keqin Bao and Kexin Yang and Le Yu and Lianghao Deng and Mei Li and Mingfeng Xue and Mingze Li and Pei Zhang and Peng Wang and Qin Zhu and Rui Men and Ruize Gao and Shixuan Liu and Shuang Luo and Tianhao Li and Tianyi Tang and Wenbiao Yin and Xingzhang Ren and Xinyu Wang and Xinyu Zhang and Xuancheng Ren and Yang Fan and Yang Su and Yichang Zhang and Yinger Zhang and Yu Wan and Yuqiong Liu and Zekun Wang and Zeyu Cui and Zhenru Zhang and Zhipeng Zhou and Zihan Qiu},
 year = {2025},
 eprint = {2505.09388},
 archivePrefix = {arXiv},
 primaryClass = {cs.CL},
 url = {https://arxiv.org/abs/2505.09388}
}

@inproceedings{yu2025dapo,
 title = {{DAPO}: An Open-Source {LLM} Reinforcement Learning System at Scale},
 author = {Qiying Yu and Zheng Zhang and Ruofei Zhu and Yufeng Yuan and Xiaochen Zuo and Yu Yue and Weinan Dai and Tiantian Fan and Gaohong Liu and Juncai Liu and LingJun Liu and Xin Liu and Haibin Lin and Zhiqi Lin and Bole Ma and Guangming Sheng and Yuxuan Tong and Chi Zhang and Mofan Zhang and Ru Zhang and Wang Zhang and Hang Zhu and Jinhua Zhu and Jiaze Chen and Jiangjie Chen and Chengyi Wang and Hongli Yu and Yuxuan Song and Xiangpeng Wei and Hao Zhou and Jingjing Liu and Wei-Ying Ma and Ya-Qin Zhang and Lin Yan and Yonghui Wu and Mingxuan Wang},
 booktitle = {The Thirty-ninth Annual Conference on Neural Information Processing Systems},
 year = {2025}
}

@misc{aime24,
 title = {American Invitational Mathematics Examination ({AIME}) 2024},
 author = {Zhang, Yifan and Math-AI, Team},
 year = {2024}
}

@misc{aime25,
 title = {American Invitational Mathematics Examination ({AIME}) 2025},
 author = {Zhang, Yifan and Math-AI, Team},
 year = {2025}
}

@misc{yang2026pruneopdefficientreliableonpolicy,
      title={Prune-OPD: Efficient and Reliable On-Policy Distillation for Long-Horizon Reasoning}, 
      author={Zhicheng Yang and Zhijiang Guo and Yifan Song and Minrui Xu and Yongxin Wang and Yiwei Wang and Xiaodan Liang and Jing Tang},
      year={2026},
      eprint={2605.07804},
      archivePrefix={arXiv},
      primaryClass={cs.LG},
      url={https://arxiv.org/abs/2605.07804}, 
}

@article{lu2025opd,
  author = {Kevin Lu and {Thinking Machines Lab}},
  title = {On-Policy Distillation},
  journal = {Thinking Machines Lab: Connectionism},
  year = {2025},
  note = {https://thinkingmachines.ai/blog/on-policy-distillation},
}

@inproceedings{jia2026aopd,
    title = "Asymmetric On-Policy Distillation: Bridging Exploitation and Imitation at the Token Level",
    author = "Jia, Nan  and
      Yang, Haojin  and
      Ma, Xing  and
      Lian, Jiesong  and
      Zhang, Shuailiang  and
      Zhang, Weipeng  and
      Zeng, Ke  and
      Cai, Xunliang  and
      Sun, Zequn",
    booktitle = "Findings of the {A}ssociation for {C}omputational {L}inguistics: {EMNLP} 2026",
    year = "2026",
}

@inproceedings{agarwal2024gkd,
 author = {Agarwal, Rishabh and Vieillard, Nino and Zhou, Yongchao and Stanczyk, Piotr and Ramos Garea, Sabela and Geist, Matthieu and Bachem, Olivier},
 booktitle = {International Conference on Learning Representations},
 title = {On-Policy Distillation of Language Models: Learning from Self-Generated Mistakes},
 year = {2024}
}

@inproceedings{
li2026rethinking,
title={Rethinking On-Policy Distillation of Large Language Models: Phenomenology, Mechanism, and Recipe},
author={Yaxuan Li and Yuxin Zuo and Bingxiang He and Jinqian Zhang and Chaojun Xiao and Cheng Qian and Tianyu Yu and Huan-ang Gao and Wenkai Yang and Zhiyuan Liu and Ning Ding},
booktitle={ICML 2026 Workshop on Foundations of Deep Generative Models: Understanding Memorization, Generalization, and Reasoning},
year={2026},
}

@misc{cui2025process,
 title = {Process Reinforcement through Implicit Rewards},
 author = {Ganqu Cui and Lifan Yuan and Zefan Wang and Hanbin Wang and Yuchen Zhang and Jiacheng Chen and Wendi Li and Bingxiang He and Yuchen Fan and Tianyu Yu and Qixin Xu and Weize Chen and Jiarui Yuan and Huayu Chen and Kaiyan Zhang and Xingtai Lv and Shuo Wang and Yuan Yao and Xu Han and Hao Peng and Yu Cheng and Zhiyuan Liu and Maosong Sun and Bowen Zhou and Ning Ding},
 year = {2025},
 eprint = {2502.01456},
 archivePrefix = {arXiv},
 primaryClass = {cs.LG},
 url = {https://arxiv.org/abs/2502.01456}
}

@misc{he2025justrl,
 title = {{JustRL}: Scaling a 1.5B {LLM} with a Simple {RL} Recipe},
 author = {Bingxiang He and Zekai Qu and Zeyuan Liu and Yinghao Chen and Yuxin Zuo and Cheng Qian and Kaiyan Zhang and Weize Chen and Chaojun Xiao and Ganqu Cui and Ning Ding and Zhiyuan Liu},
 year = {2025},
 eprint = {2512.16649},
 archivePrefix = {arXiv},
 primaryClass = {cs.CL},
 url = {https://arxiv.org/abs/2512.16649}
}

@misc{deepseek2025distillqwen,
      title={DeepSeek-R1: Incentivizing Reasoning Capability in LLMs via Reinforcement Learning}, 
      author={DeepSeek-AI},
      year={2025},
      eprint={2501.12948},
      archivePrefix={arXiv},
      primaryClass={cs.CL},
      url={https://arxiv.org/abs/2501.12948}, 
}

@misc{aime26,
 title = {American Invitational Mathematics Examination ({AIME}) 2026},
 author = {Zhang, Yifan and Math-AI, Team},
 year = {2026},
}

@misc{hmmt2025archive,
 title = {Harvard--MIT Mathematics Tournament: February 2025 Problems and Results},
 author = {{HMMT}},
 year = {2025},
 url = {https://www.hmmt.org/www/archive/282}
}

@inproceedings{lewkowycz2022minerva,
 author = {Lewkowycz, Aitor and Andreassen, Anders and Dohan, David and Dyer, Ethan and Michalewski, Henryk and Ramasesh, Vinay and Slone, Ambrose and Anil, Cem and Schlag, Imanol and Gutman-Solo, Theo and Wu, Yuhuai and Neyshabur, Behnam and Gur-Ari, Guy and Misra, Vedant},
 booktitle = {Advances in Neural Information Processing Systems},
 title = {Solving Quantitative Reasoning Problems with Language Models},
 year = {2022}
}

@inproceedings{he2024olympiadbench,
    title = "{O}lympiad{B}ench: A Challenging Benchmark for Promoting {AGI} with Olympiad-Level Bilingual Multimodal Scientific Problems",
    author = "He, Chaoqun  and
      Luo, Renjie  and
      Bai, Yuzhuo  and
      Hu, Shengding  and
      Thai, Zhen  and
      Shen, Junhao  and
      Hu, Jinyi  and
      Han, Xu  and
      Huang, Yujie  and
      Zhang, Yuxiang  and
      Liu, Jie  and
      Qi, Lei  and
      Liu, Zhiyuan  and
      Sun, Maosong",
    booktitle = "Proceedings of the 62nd Annual Meeting of the {A}ssociation for {C}omputational {L}inguistics (Volume 1: Long Papers)",
    year = "2024",
}

@misc{austin2021program,
 title = {Program Synthesis with Large Language Models},
 author = {Jacob Austin and Augustus Odena and Maxwell Nye and Maarten Bosma and Henryk Michalewski and David Dohan and Ellen Jiang and Carrie Cai and Michael Terry and Quoc Le and Charles Sutton},
 year = {2021},
 eprint = {2108.07732},
 archivePrefix = {arXiv},
 primaryClass = {cs.PL},
 url = {https://arxiv.org/abs/2108.07732}
}

@inproceedings{liu2023evalplus,
 author = {Liu, Jiawei and Xia, Chunqiu Steven and Wang, Yuyao and Zhang, Lingming},
 booktitle = {Advances in Neural Information Processing Systems},
 title = {Is Your Code Generated by ChatGPT Really Correct? Rigorous Evaluation of Large Language Models for Code Generation},
 year = {2023}
}

@inproceedings{jain2024livecodebench,
 author = {Jain, Naman and Han, King and Gu, Alex and Li, Wen-Ding and Yan, Fanjia and Zhang, Tianjun and Wang, Sida and Solar-Lezama, Armando and Sen, Koushik and Stoica, Ion},
 booktitle = {International Conference on Learning Representations},
 title = {LiveCodeBench: Holistic and Contamination Free Evaluation of Large Language Models for Code},
 year = {2025}
}

@misc{yang2026exopd,
  title={Learning beyond Teacher: Generalized On-Policy Distillation with Reward Extrapolation}, 
  author={Wenkai Yang and Weijie Liu and Ruobing Xie and Kai Yang and Saiyong Yang and Yankai Lin},
  year={2026},
  eprint={2602.12125},
  archivePrefix={arXiv},
  primaryClass={cs.LG},
  url={https://arxiv.org/abs/2602.12125}, 
}

@misc{yu2026mismatchmattersonpolicydistillation,
      title={Mismatch Matters: On-Policy Distillation Beyond Token Agreement}, 
      author={Zichao Yu and Chengzhi Yu and Shengze Xu and Yujin Han and Bingqing Jiang and Xu Wang and Difan Zou},
      year={2026},
      eprint={2608.09836},
      archivePrefix={arXiv},
      primaryClass={cs.AI},
      url={https://arxiv.org/abs/2608.09836}, 
}

@misc{xu2026tiptokenimportanceonpolicy,
      title={TIP: Token Importance in On-Policy Distillation}, 
      author={Yuanda Xu and Hejian Sang and Zhengze Zhou and Ran He and Zhipeng Wang and Alborz Geramifard},
      year={2026},
      eprint={2604.14084},
      archivePrefix={arXiv},
      primaryClass={cs.LG},
      url={https://arxiv.org/abs/2604.14084}, 
}

@InProceedings{killamsetty2021gradmatch,
  title = 	 {GRAD-MATCH: Gradient Matching based Data Subset Selection for Efficient Deep Model Training},
  author =       {Killamsetty, Krishnateja and S, Durga and Ramakrishnan, Ganesh and De, Abir and Iyer, Rishabh},
  booktitle = 	 {Proceedings of the 38th International Conference on Machine Learning},
  year = 	 {2021},
}

@misc{mccandlish2018empirical,
      title={An Empirical Model of Large-Batch Training}, 
      author={Sam McCandlish and Jared Kaplan and Dario Amodei and OpenAI Dota Team},
      year={2018},
      eprint={1812.06162},
      archivePrefix={arXiv},
      primaryClass={cs.LG},
      url={https://arxiv.org/abs/1812.06162}, 
}

@inproceedings{ouyang2022training,
 author = {Ouyang, Long and Wu, Jeffrey and Jiang, Xu and Almeida, Diogo and Wainwright, Carroll and Mishkin, Pamela and Zhang, Chong and Agarwal, Sandhini and Slama, Katarina and Ray, Alex and Schulman, John and Hilton, Jacob and Kelton, Fraser and Miller, Luke and Simens, Maddie and Askell, Amanda and Welinder, Peter and Christiano, Paul F and Leike, Jan and Lowe, Ryan},
 booktitle = {Advances in Neural Information Processing Systems},
 title = {Training language models to follow instructions with human feedback},
 year = {2022}
}

@article{chung2024scaling,
  author  = {Hyung Won Chung and Le Hou and Shayne Longpre and Barret Zoph and Yi Tay and William Fedus and Yunxuan Li and Xuezhi Wang and Mostafa Dehghani and Siddhartha Brahma and Albert Webson and Shixiang Shane Gu and Zhuyun Dai and Mirac Suzgun and Xinyun Chen and Aakanksha Chowdhery and Alex Castro-Ros and Marie Pellat and Kevin Robinson and Dasha Valter and Sharan Narang and Gaurav Mishra and Adams Yu and Vincent Zhao and Yanping Huang and Andrew Dai and Hongkun Yu and Slav Petrov and Ed H. Chi and Jeff Dean and Jacob Devlin and Adam Roberts and Denny Zhou and Quoc V. Le and Jason Wei},
  title   = {Scaling Instruction-Finetuned Language Models},
  journal = {Journal of Machine Learning Research},
  year    = {2024},
}

@inproceedings{kim2016sequence,
    title = "Sequence-Level Knowledge Distillation",
    author = "Kim, Yoon  and
      Rush, Alexander M.",
    booktitle = "Proceedings of the 2016 Conference on Empirical Methods in Natural Language Processing",
    year = "2016",
}

@inproceedings{lightman2024verify,
  title = {Let's Verify Step by Step},
  author = {Lightman, Hunter and Kosaraju, Vineet and Burda, Yura and Edwards, Harri and Baker, Bowen and Lee, Teddy and Leike, Jan and Schulman, John and Sutskever, Ilya and Cobbe, Karl},
  booktitle = {International Conference on Learning Representations},
  year = {2024},
}

@inproceedings{gu2024minillm,
 author = {Gu, Yuxian and Dong, Li and Wei, Furu and Huang, Minlie},
 booktitle = {International Conference on Learning Representations},
 title = {MiniLLM: Knowledge Distillation of Large Language Models},
 year = {2024}
}

@inproceedings{xiong-etal-2026-aapo,
    title = "{AAPO}: Enhancing the Reasoning Capabilities of {LLM}s with Advantage Margin",
    author = "Xiong, Jian  and
      Zhou, Jingbo  and
      Ye, Jingyong  and
      Huang, Qiang  and
      Dou, Dejing",
    booktitle = "Proceedings of the 64th Annual Meeting of the {A}ssociation for {C}omputational {L}inguistics (Volume 1: Long Papers)",
    year = "2026",
}

@misc{zhang2026omegausebuildinggeneralpurposegui,
      title={OmegaUse: Building a General-Purpose GUI Agent for Autonomous Task Execution}, 
      author={Le Zhang and Yixiong Xiao and Xinjiang Lu and Jingjia Cao and Yusai Zhao and Jingbo Zhou and Lang An and Zikan Feng and Wanxiang Sha and Yu Shi and Congxi Xiao and Jian Xiong and Yankai Zhang and Hua Wu and Haifeng Wang},
      year={2026},
      eprint={2601.20380},
      archivePrefix={arXiv},
      primaryClass={cs.AI},
      url={https://arxiv.org/abs/2601.20380}, 
}

@inproceedings{kwon2023efficient,
  title={Efficient Memory Management for Large Language Model Serving with PagedAttention},
  author={Woosuk Kwon and Zhuohan Li and Siyuan Zhuang and Ying Sheng and Lianmin Zheng and Cody Hao Yu and Joseph E. Gonzalez and Hao Zhang and Ion Stoica},
  booktitle={Proceedings of the ACM SIGOPS 29th Symposium on Operating Systems Principles},
  year={2023}
}

@InProceedings{de2017automated,
  title = 	 {{Automated Inference with Adaptive Batches}},
  author = 	 {De, Soham and Yadav, Abhay and Jacobs, David and Goldstein, Tom},
  booktitle = 	 {Proceedings of the 20th International Conference on Artificial Intelligence and Statistics},
  year = 	 {2017},
}

@InProceedings{balles2018dissecting,
  title = 	 {Dissecting Adam: The Sign, Magnitude and Variance of Stochastic Gradients},
  author =       {Balles, Lukas and Hennig, Philipp},
  booktitle = 	 {Proceedings of the 35th International Conference on Machine Learning},
  year = 	 {2018},
}
\bibliographystyle{colm2026_conference}

\clearpage
\appendix

\end{document}